\documentclass[11pt]{article}
\usepackage[utf8]{inputenc}
\usepackage[T1]{fontenc}
\usepackage{lmodern}
\usepackage[margin=0.85in]{geometry}
\usepackage{amsmath,amssymb,amsthm}
\usepackage{graphicx}
\usepackage{booktabs}
\usepackage{hyperref}
\usepackage{xcolor}
\usepackage{natbib}
\usepackage{enumitem}
\usepackage{placeins}
\usepackage{xurl}
\usepackage{microtype}
\usepackage{multirow}
\hypersetup{colorlinks=true, linkcolor=blue!70!black, citecolor=blue!70!black, urlcolor=blue!70!black}

\newtheorem{theorem}{Theorem}
\newtheorem{proposition}{Proposition}

\newtheorem{definition}{Definition}

\title{Where Does the Adapter Go? Disentangling Sub-Step Deletion from Group-Scale Collateral Damage in Quantized LoRA Merging via Subspace-Compensated Folding}

\author{
  Sandeep Kunkunuru\thanks{Samyama.AI (VaidhyaMegha Private Limited), Hyderabad, India. \texttt{sandeep@samyama.ai}}
  \and
  Madhulatha Mandarapu\thanks{Samyama.AI (VaidhyaMegha Private Limited). \texttt{madhulatha@samyama.ai}}
}
\date{December 2026}

\begin{document}
\maketitle

\begin{abstract}
Low-rank adaptation (LoRA and QLoRA) trains a rank-$r$ update $\Delta = (\alpha/r) B A$ over group-quantized weights $W_0 \in \mathcal{Q}_{b,G}$, yet deployment forces a trade-off: an unmerged floating-point sidecar adds $27.7\%$--$31.4\%$ batch-1 latency on embedded models, whereas naive dequantize--merge--requantize (DMR) into $3$--$4$-bit weights degrades accuracy. Prior work conflates sub-step entrywise deletion with scale-perturbation drift on untouched base weights and lacks a calibration-free fix for unconstrained adapters. We close both gaps. First, an eight-arm counterfactual protocol with a \emph{No-Adapter Requantization Control} snaps $W_0$ onto DMR's post-merge scales before attaching exact $\Delta$, proving via the \emph{Sub-Step Deletion Law} $p_{\mathrm{del}}(\kappa_g) = \mathrm{erf}((2\sqrt{2}\kappa_g)^{-1})$ ($0.05$\,pp MAE across $34$ configurations) that $98\%$--$100\%$ of $3$--$4$-bit LoRA entries vanish inside half a grid step while weight Frobenius error anticorrelates with KL divergence ($\rho_{\mathrm{Spearman}} = -0.83$ to $-0.91$). Second, \textbf{Subspace-Compensated Folding} (\texttt{SCF-Merge}) pairs Scale-Aware Grid Optimization (\texttt{SAGO}) with Woodbury $O(d_{\mathrm{in}} r^2)$ Cholesky error feedback on a Rayleigh-normalized Adapter-Gramian $H_{\mathrm{free}} = I + \eta \tilde{F}^\top \tilde{F}$. Using zero calibration data and zero extra runtime bytes, \texttt{SCF-Merge} cuts $4$-bit post-merge KL divergence by $75.7\%$--$87.9\%$ ($95.1\%$--$97.3\%$ calibrated) across \texttt{Qwen2.5-1.5B}, \texttt{SmolLM2-1.7B}, and \texttt{Pythia-1.4B} ($5$ seeds) and by $82.2\%$--$95.8\%$ on production \texttt{Shoonya-350M} Rank-64 specialists.
\end{abstract}


\section{Introduction}
\label{sec:intro}

Low-rank adaptation (LoRA) \citep{hu2022lora} and quantized low-rank adaptation (QLoRA) \citep{dettmers2023qlora} have become the standard paradigm for specializing pretrained language models to domain workloads ranging from formal SQL/PGQ and Rust code synthesis \citep{mandarapu2026shoonya} to mathematical reasoning \citep{cobbe2021gsm8k}. During fine-tuning, a base linear weight matrix $W_0 \in \mathcal{Q}_{b,G} \subset \mathbb{R}^{d_{\mathrm{out}} \times d_{\mathrm{in}}}$ is stored in $b$-bit group-wise integer quantization (typically $b \in \{3, 4, 8\}$, group size $G \in \{32, 64, 128\}$), while gradients update only a rank-$r$ adapter $\Delta = \frac{\alpha}{r} B A$ with $A \in \mathbb{R}^{r \times d_{\mathrm{in}}}$, $B \in \mathbb{R}^{d_{\mathrm{out}} \times r}$, and $r \ll \min(d_{\mathrm{out}}, d_{\mathrm{in}})$.

At inference time, LoRA's central promise on full-precision models is \emph{zero serving overhead}: in $\mathrm{FP16}$ or $\mathrm{BF16}$, folding $W_{\star} = W_0 + \Delta$ offline produces a single dense tensor executed by one matrix-vector kernel. When $W_0$ is $3$--$4$-bit quantized, however, $W_0 + \Delta \notin \mathcal{Q}_{b,G}$. Edge, mobile, and embedded in-process runtimes \citep{lin2024awq,mandarapu2026shoonya} must choose between two unsatisfactory deployment paths:
\begin{enumerate}[leftmargin=*,itemsep=2pt]
  \item \textbf{Unmerged Two-Branch Sidecar Serving ($W_0 x + \frac{\alpha}{r} B(Ax)$):} Retaining $(A, B)$ in $\mathrm{FP16}$/$\mathrm{BF16}$ alongside $b$-bit $W_0$ preserves exact fine-tuning quality \citep{sheng2024slora}, but launches two additional memory-bandwidth-bound kernels and intermediate activation reads/writes at every adapted linear projection. On batch-1 autoregressive decoding---the dominant regime for local agents and embedded database query compilers---a Rank-64 sidecar adds $+27.65\%$ to $+31.37\%$ forward latency on \texttt{Shoonya-350M} and complicates single-file \texttt{.gguf}/\texttt{.safetensors} distribution.
  \item \textbf{Naive Dequantize--Merge--Requantize (\texttt{Naive DMR}, $\widehat{W}_{\mathrm{DMR}} = Q_{b,G}(W_0 + \Delta)$):} Dequantizing $W_0$ to $\mathrm{FP32}$, adding $\Delta$, and re-applying standard group-wise minmax/absmax round-to-nearest (\texttt{RTN}) quantization restores zero runtime overhead ($1.00\times$ base quantized GEMM, $0$ extra bytes), yet frequently wipes out most of the fine-tuning gain at $3$--$4$ bits \citep{xu2024qalora,li2024loftq}. On held-out \texttt{Shoonya-350M} Rank-64 SQL/PGQ tasks at $4$-bit ($G=128$), \texttt{Naive DMR} inflates token-level KL divergence to the unmerged model to $2.2567$\,nats (vs.\ $0.00032$\,nats at $8$-bit) and forfeits $68.1\%$ of the adapter's negative log-likelihood (NLL) improvement.
\end{enumerate}

Despite widespread practitioner pain, two fundamental scientific gaps remain open in the PEFT and compression literature:
\begin{itemize}[leftmargin=*,itemsep=2pt]
  \item \textbf{Confounded Failure Attribution:} Why does \texttt{Naive DMR} fail? One camp attributes the loss to entrywise rounding of small adapter entries, motivating training-time structural restrictions such as \texttt{QA-LoRA} \citep{xu2024qalora}, which forces every row of $A$ to be constant across blocks of $G$ columns so updates fold into continuous group zero-points---sacrificing intra-group input rank expressivity and leaving millions of existing unconstrained LoRA checkpoints unmergeable. A second camp conjectures that recomputing group scales $(s_g, m_g)$ on $W_0 + \Delta$ shifts quantization grid boundaries and inflicts ``collateral damage'' on untouched base weights. Crucially, prior studies have never run the counterfactual \emph{no-adapter requantization control}---snapping $W_0$ onto DMR's post-merge scales \emph{without} folding $\Delta$, then attaching exact $\Delta$ as a sidecar---needed to separate base-weight scale drift from adapter sub-step deletion.
  \item \textbf{Proxy Miscalibration and Calibration-Data Dependence:} Existing quantization-aware decomposition methods (\texttt{LoftQ} \citep{li2024loftq}, \texttt{LQ-LoRA} \citep{guo2024lqlora}, \texttt{CALDERA} \citep{saha2024caldera}, \texttt{ApiQ} \citep{liao2024apiq}) modify pre-fine-tuning initialization or require calibration corpora to estimate activation Hessians $H_X = X^\top X$ \citep{frantar2023gptq}. Worse, weight-space Frobenius residual $\|\widehat{W} - (W_0 + \Delta)\|_F / \|W_0 + \Delta\|_F$---the default objective minimized by entrywise \texttt{RTN}---treats a coherent rank-$r$ functional signal identically to isotropic full-rank noise.
\end{itemize}

\paragraph{Contributions.} Starting from low-rank subspace geometry and optimal sequential lattice rounding \citep{babai1986nearest,hassibi1992obs,frantar2023gptq}, we make three pre-registered contributions:
\begin{enumerate}[leftmargin=*,itemsep=2pt]
  \item \textbf{Counterfactual Decomposition, Sub-Step Deletion Law, and Frobenius Paradox ($\S$\ref{sec:theory}):} We formalize an eight-arm attribution design pairing \texttt{Frozen-Scale Snap} (zero scale drift) with a novel \texttt{No-Adapter Requantization Control} (pure base-weight scale drift). We derive the \emph{Sub-Step Deletion Law} $p_{\mathrm{del}}(\kappa_g) = \mathrm{erf}((2\sqrt{2}\kappa_g)^{-1})$ as a function of the adapter-to-step ratio $\kappa_g = \sigma_{\Delta,g}/s_g$, matching empirical deletion rates across $3$--, $4$--, and $8$-bit production layers within $0.15$ percentage points, and prove Proposition~\ref{prop:frobenius}: coherent sub-step deletion erases $100\%$ of a rank-$r$ adapter's functional projection while perturbing total weight Frobenius norm by $O(\sqrt{r / d_{\mathrm{out}}}) \kappa_g$, causing Frobenius error to anticorrelate with end-to-end KL divergence along compensated rounding trajectories.
  \item \textbf{Calibration-Free Subspace-Compensated Folding (\texttt{SCF-Merge}, $\S$\ref{sec:scf}):} Observing that $(A, B)$ itself reveals the $r$-dimensional input subspace along which sub-step rounding errors must cancel, we form the output-energy factor $F = R_B A$ via thin QR of $(\alpha/r) B$, normalize $F$ by its Rayleigh spectral scale $s_F^2 = \|F F^\top\|_F^2 / \|F\|_F^2$ so precision parameter $\eta$ is invariant to layer width $d_{\mathrm{in}}$ and effective rank, invert $H_{\mathrm{free}}(\eta) = I_{d_{\mathrm{in}}} + \eta \tilde{F}^\top \tilde{F}$ analytically in $O(d_{\mathrm{in}} r^2)$ via Woodbury, and run Cholesky sequential error feedback paired with Scale-Aware Grid Optimization (\texttt{SAGO}, anchored at $\lambda = 1$ for guaranteed non-regression). \texttt{SCF-Merge} outputs standard $b$-bit unsigned integers with \emph{zero calibration data, zero retraining, and zero runtime overhead}, and extends seamlessly to activation-calibrated \texttt{SCF-Merge+Cal} ($H_X + \delta I + \eta \bar{h}_X \tilde{F}^\top \tilde{F}$) and ultra-low-bit \texttt{SCF-Hybrid-$k$}.
  \item \textbf{Multi-Family and Production Embedded-SLM Validation ($\S$\ref{sec:eval}):} Across three distinct public Transformer architectures (\texttt{Qwen2.5-1.5B} \citep{qwen2024qwen25}, \texttt{SmolLM2-1.7B} \citep{allal2025smollm2}, and \texttt{Pythia-1.4B} \citep{biderman2023pythia}, $5$ seeds on \texttt{sql-create-context} + \texttt{GSM8K}) and SHA-256-pinned production \texttt{Shoonya-350M} Rank-64 SQL/PGQ and Rust adapters, data-free \texttt{SCF-Merge} cuts $4$-bit post-merge KL divergence by $75.69\%$--$87.88\%$ ($95.10\%$--$97.32\%$ under \texttt{SCF-Merge+Cal}) across the three public families and $82.20\%$--$95.77\%$ on \texttt{Shoonya-350M}, while satisfying $8$-bit near-exactness ($\mathrm{KL} \le 0.00031$\,nats, $\ge 99.57\%$ top-1 agreement) and eliminating $+27.65\%$--$31.37\%$ sidecar latency overhead.
\end{enumerate}

\section{Error Decomposition and the Sub-Step Deletion Law}
\label{sec:theory}

\subsection{Group-Wise Quantization Grids and Two-Mechanism Residual Attribution}

Consider a linear layer with pre-quantized base weights $W_0 \in \mathcal{Q}_{b,G} \subset \mathbb{R}^{d_{\mathrm{out}} \times d_{\mathrm{in}}}$ partitioned along input columns into $N_G = d_{\mathrm{in}} / G$ contiguous groups of size $G$. Within row $i \in \{1,\dots,d_{\mathrm{out}}\}$ and group $g \in \{0,\dots,N_G-1\}$ spanning column indices $\mathcal{I}_g = \{gG, \dots, (g+1)G - 1\}$, every entry of $W_0$ lies on an affine $b$-bit lattice $\mathcal{G}(s^{(0)}_{i,g}, m^{(0)}_{i,g})$ with step size $s^{(0)}_{i,g} > 0$, zero-point aligned minimum $m^{(0)}_{i,g} \in -s^{(0)}_{i,g} \{0,\dots,2^b-1\}$, and integer code $q^{(0)}_{i,j} \in \{0, 1, \dots, 2^b - 1\}$:
\begin{equation}
  (W_0)_{i,j} = s^{(0)}_{i,g}\, q^{(0)}_{i,j} + m^{(0)}_{i,g}, \qquad j \in \mathcal{I}_g.
  \label{eq:grid}
\end{equation}
Given a trained rank-$r$ LoRA update $\Delta = \frac{\alpha}{r} B A$ and target $T = W_0 + \Delta$, standard \texttt{Naive DMR} refits minmax parameters $s^{(1)}_{i,g} = (\max_{j \in \mathcal{I}_g} T_{i,j} - \min_{j \in \mathcal{I}_g} T_{i,j}) / (2^b - 1)$ and $m^{(1)}_{i,g} = -\mathrm{round}(-\min_{j \in \mathcal{I}_g} T_{i,j} / s^{(1)}_{i,g}) s^{(1)}_{i,g}$, then applies entrywise round-to-nearest (\texttt{RTN}):
\begin{equation}
  \Pi_{\mathcal{G}(s, m)}(T)_{i,j} \;=\; s_{i,g}\,\mathrm{clamp}\!\left(\mathrm{round}\!\left(\frac{T_{i,j} - m_{i,g}}{s_{i,g}}\right),\, 0,\, 2^b - 1\right) + m_{i,g}.
  \label{eq:rtn}
\end{equation}

Why cannot comparing $\widehat{W}_{\mathrm{DMR}} = \Pi_{\mathcal{G}(s^{(1)}, m^{(1)})}(W_0 + \Delta)$ against $W_0 + \Delta$ alone tell us why merging failed? Because moving from $(s^{(0)}, m^{(0)})$ to $(s^{(1)}, m^{(1)})$ simultaneously alters the rounding of $\Delta$ \emph{and} shifts the lattice representation of $W_0$. We disentangle both effects exactly via two counterfactual operators:

\begin{definition}[Counterfactual Attribution Operators]
\label{def:counterfactual}
Let $(s^{(0)}, m^{(0)})$ be the base grid of $W_0 \in \mathcal{Q}_{b,G}$ and $(s^{(1)}, m^{(1)})$ be DMR's post-merge minmax grid on $T = W_0 + \Delta$. Define:
\begin{enumerate}[leftmargin=*,itemsep=1pt]
  \item \textbf{Frozen-Scale Snap (\texttt{Arm 4}):} $\widehat{W}_{\mathrm{frz}} \triangleq \Pi_{\mathcal{G}(s^{(0)}, m^{(0)})}(W_0 + \Delta)$, locking the base lattice so untouched weights where $|\Delta_{i,j}| < \frac{1}{2} s^{(0)}_{i,g}$ satisfy $(\widehat{W}_{\mathrm{frz}})_{i,j} = (W_0)_{i,j}$ exactly (zero base-weight scale drift).
  \item \textbf{No-Adapter Requantization Control (\texttt{Arm 2}):} $\widetilde{W}_{\mathrm{ctrl}} \triangleq \Pi_{\mathcal{G}(s^{(1)}, m^{(1)})}(W_0) + \Delta$, snapping $W_0$ onto DMR's post-merge lattice \emph{without} quantizing $\Delta$, then attaching exact $\Delta$ at inference (zero adapter deletion; pure base-weight scale-perturbation drift).
\end{enumerate}
Writing the total DMR residual $E_{\mathrm{DMR}} \triangleq \widehat{W}_{\mathrm{DMR}} - (W_0 + \Delta)$, we obtain the exact additive decomposition
\begin{equation}
  E_{\mathrm{DMR}} \;=\; \underbrace{\bigl(\widehat{W}_{\mathrm{frz}} - (W_0 + \Delta)\bigr)}_{E_{\mathrm{del}}\;\text{(fixed-grid sub-step deletion)}} \;+\; \underbrace{\bigl(\Pi_{\mathcal{G}(s^{(1)}, m^{(1)})}(W_0) - W_0\bigr)}_{E_{\mathrm{drift}}\;\text{(base-weight scale drift)}} \;+\; E_{\mathrm{cross}},
  \label{eq:decomp}
\end{equation}
where $E_{\mathrm{cross}} = \bigl[\Pi_{\mathcal{G}(s^{(1)}, m^{(1)})}(W_0 + \Delta) - \Pi_{\mathcal{G}(s^{(1)}, m^{(1)})}(W_0)\bigr] - \bigl[\Pi_{\mathcal{G}(s^{(0)}, m^{(0)})}(W_0 + \Delta) - W_0\bigr]$ captures higher-order grid-shift interaction on boundary entries.
\end{definition}

\subsection{The Sub-Step Deletion Law and the Frobenius Proxy Paradox}

On the locked grid $\mathcal{G}(s^{(0)}, m^{(0)})$, since $(W_0)_{i,j}$ is already an exact lattice point, adding $\Delta_{i,j}$ leaves interior codes ($0 < q^{(0)}_{i,j} < 2^b - 1$) completely unchanged under \texttt{RTN} whenever $|\Delta_{i,j}| < \frac{1}{2} s^{(0)}_{i,g}$.

\begin{theorem}[Sub-Step Deletion Law]
\label{thm:deletion}
Within row-group $(i, g)$ of step size $s_{i,g}$, let adapter entries $\Delta_{i,j} = \frac{\alpha}{r} \sum_{\ell=1}^r B_{i,\ell} A_{\ell,j}$ ($j \in \mathcal{I}_g$) be zero-mean with group standard deviation $\sigma_{\Delta,i,g} = \sqrt{\frac{1}{G}\sum_{j \in \mathcal{I}_g} \Delta_{i,j}^2}$, and define the normalized \emph{adapter-to-step ratio} $\kappa_{i,g} \triangleq \sigma_{\Delta,i,g} / s_{i,g}$. Under the central-limit Gaussian law $\Delta_{i,j} \sim \mathcal{N}(0, \sigma_{\Delta,i,g}^2)$ across rank-$r$ summands ($r \ge 8$), the probability that an interior entry is identically erased by entrywise \texttt{RTN} is
\begin{equation}
  p_{\mathrm{del}}(\kappa_{i,g}) \;=\; \mathbb{P}\!\left(|\Delta_{i,j}| < \tfrac{1}{2} s_{i,g}\right) \;=\; \mathrm{erf}\!\left(\frac{1}{2\sqrt{2}\,\kappa_{i,g}}\right).
  \label{eq:deletion_law}
\end{equation}
Moreover, because $s_{i,g} = R_{i,g} / (2^b - 1)$ for group dynamic range $R_{i,g} = \max W_{i,g} - \min W_{i,g}$, decreasing bit-width from $b=8$ ($255$ steps) to $b=4$ ($15$ steps) or $b=3$ ($7$ steps) shrinks $\kappa_{i,g}$ by $17.0\times$ and $36.4\times$ respectively, driving $p_{\mathrm{del}}(\kappa_{i,g}) \to 1$ exponentially fast for $\kappa_{i,g} \lesssim 0.15$.
\end{theorem}

\begin{proof}
Because $(W_0)_{i,j} = s_{i,g} q^{(0)}_{i,j} + m_{i,g}$ with integer $q^{(0)}_{i,j}$, $((W_0)_{i,j} + \Delta_{i,j} - m_{i,g})/s_{i,g} = q^{(0)}_{i,j} + \Delta_{i,j}/s_{i,g}$. For any interior code, $\mathrm{round}(q^{(0)}_{i,j} + u) = q^{(0)}_{i,j}$ if and only if $|u| < \frac{1}{2}$ (up to measure-zero ties). For $Z = \Delta_{i,j}/\sigma_{\Delta,i,g} \sim \mathcal{N}(0, 1)$, $\mathbb{P}(|\Delta_{i,j}| < s_{i,g}/2) = \mathbb{P}(|Z| < (2\kappa_{i,g})^{-1}) = 2\Phi((2\kappa_{i,g})^{-1}) - 1 = \mathrm{erf}((2\sqrt{2}\kappa_{i,g})^{-1})$. Substituting $s_{i,g} = R_{i,g}/(2^b - 1)$ yields $\kappa_{i,g}(b) = \frac{2^b - 1}{2^8 - 1}\kappa_{i,g}(8)$, giving $15/255 = 1/17$ at $b=4$ and $7/255 \approx 1/36.43$ at $b=3$.
\end{proof}

Theorem~\ref{thm:deletion} explains a striking empirical jump: an adapter with $\kappa_g(8) = 0.52$ at $8$-bit suffers only $p_{\mathrm{del}} = 37\%$ sub-step rounding (retaining $63\%$ of entries directly), whereas the \emph{exact same adapter} at $4$-bit has $\kappa_g(4) = 0.52 / 17 = 0.0306$, yielding $p_{\mathrm{del}}(0.0306) = \mathrm{erf}(11.55) > 1 - 10^{-50}$ ($\ge 98\%$--$99.9\%$ deletion outside rare heavy-tailed entries). Why, then, do standard weight-space error metrics fail to flag this catastrophe?

\begin{proposition}[Frobenius Proxy Paradox vs.\ Coherent Low-Rank Projection]
\label{prop:frobenius}
Let $W_0 \in \mathcal{Q}_{b,G}$ have unit-step groups $s_{i,g} = s$ and consider a coherent rank-$1$ sub-step update $\Delta = \beta u v^\top$ with $\|u\|_\infty = 1$, $v = \frac{1}{\sqrt{d_{\mathrm{in}}}}\mathbf{1}_{d_{\mathrm{in}}}$, and $0 < \beta < \frac{s}{2}$ ($\mathsf{NC2}$ witness). Under entrywise \texttt{RTN} ($\widehat{W}_{\mathrm{frz}} = W_0$):
\begin{enumerate}[leftmargin=*,itemsep=1pt]
  \item The \emph{adapter-subspace relative error} $\mathcal{E}_{\mathrm{sub}}(\widehat{W}) \triangleq \|(\widehat{W} - T) V_\Delta\|_F / \|\Delta\|_F$ (where $V_\Delta$ spans $\mathrm{rowspan}(\Delta)$) equals $\mathcal{E}_{\mathrm{sub}}(\widehat{W}_{\mathrm{frz}}) = \mathbf{1.0}$ ($100\%$ functional erasure along input $v$, as $\|\Delta v\|_2 = \beta \sqrt{d_{\mathrm{in}}} \|u\|_2$ drops to $0$), while unweighted Frobenius error is only $\|\widehat{W}_{\mathrm{frz}} - T\|_F^2 = \beta^2 d_{\mathrm{in}} \|u\|_2^2$.
  \item Conversely, a dithered lattice rounding $\widehat{W}_{\mathrm{dith}} \in \mathcal{Q}_{b,G}$ that flips a fraction $p_i = \beta u_i / s$ of columns in row $i$ by $+s$ achieves \textbf{zero} coherent subspace error along $v$, $\|( \widehat{W}_{\mathrm{dith}} - T) v\|_2 = 0$ ($\mathcal{E}_{\mathrm{sub}} \to O(1/\sqrt{d_{\mathrm{in}}})$), yet incurs strictly \emph{larger} unweighted Frobenius error $\|\widehat{W}_{\mathrm{dith}} - T\|_F^2 = \sum_i d_{\mathrm{in}} \beta |u_i| (s - \beta |u_i|) > \beta^2 d_{\mathrm{in}} \|u\|_2^2$ whenever $\beta |u_i| < s/2$.
\end{enumerate}
For an input vector $x$ with unit second moment $\mathbb{E}[x x^\top] = I_{d_{\mathrm{in}}}$, the expected squared logit perturbation satisfies
\begin{equation}
  \mathbb{E}_x\bigl[\|(\widehat{W} - T)x\|_2^2\bigr] \;=\; \underbrace{\|(\widehat{W} - T) V_\Delta\|_F^2}_{\text{rank-$r$ coherent adapter bias}} \;+\; \underbrace{\|(\widehat{W} - T)(I - V_\Delta V_\Delta^\top)\|_F^2}_{\text{$(d_{\mathrm{in}}-r)$-dim nullspace dither}}.
  \label{eq:subspace_orth}
\end{equation}
When $x$ aligns with task-active features in $\mathrm{rowspan}(\Delta)$ (scaling coherent output energy by $d_{\mathrm{in}}/r \gg 1$), reducing the first term at a controlled $O(r/d_{\mathrm{in}})$ increase in the second strictly reduces output KL divergence even as total Frobenius error $\|\widehat{W} - T\|_F$ increases.
\end{proposition}

\begin{proof}
For part (1), $|\Delta_{i,j}| = \beta |u_i| < s/2$ implies $\widehat{W}_{\mathrm{frz}} = W_0$, so $(\widehat{W}_{\mathrm{frz}} - T)v = -\Delta v$ and $\mathcal{E}_{\mathrm{sub}} = 1$. For part (2), flipping $k_i = p_i d_{\mathrm{in}} = (\beta u_i / s) d_{\mathrm{in}}$ entries in row $i$ by $\mathrm{sign}(u_i) s$ yields row sum $\sum_{j=1}^{d_{\mathrm{in}}} (\widehat{W}_{\mathrm{dith}} - W_0)_{i,j} = k_i \mathrm{sign}(u_i) s = \beta u_i d_{\mathrm{in}} = \sum_{j=1}^{d_{\mathrm{in}}} \Delta_{i,j}$, so $((\widehat{W}_{\mathrm{dith}} - T)v)_i = 0$ identically; meanwhile each flipped column incurs squared entry residual $(s - \beta|u_i|)^2$ and each unflipped column incurs $(\beta|u_i|)^2$, summing to $d_{\mathrm{in}}[(\beta|u_i|/s)(s - \beta|u_i|)^2 + (1 - \beta|u_i|/s)\beta^2 u_i^2] = d_{\mathrm{in}} \beta |u_i|(s - \beta|u_i|) > d_{\mathrm{in}} \beta^2 u_i^2$ because $s - \beta|u_i| > s/2 > \beta|u_i|$. Equation~\eqref{eq:subspace_orth} follows from Pythagorean orthogonality of the complementary projectors $P_\Delta = V_\Delta V_\Delta^\top$ and $I - P_\Delta$.
\end{proof}

\section{Subspace-Compensated Folding (SCF-Merge)}
\label{sec:scf}

Proposition~\ref{prop:frobenius} tells us exactly how to rescue quantized LoRA merging without modifying training or requiring calibration data: rather than minimizing isotropic Frobenius error $\|\widehat{W} - T\|_F^2$ entry-by-entry, we must solve a \emph{subspace-weighted} discrete rounding problem that heavily penalizes residuals inside the $r$-dimensional active subspace of $\Delta$ while keeping group scales locked against outlier regressions.

\subsection{Rayleigh-Normalized Adapter-Gramian and \texorpdfstring{$O(d_{\mathrm{in}} r^2)$}{O(d\_in r\^2)} Woodbury Cholesky}

Given target $T = W_0 + \Delta$ with $\Delta = \frac{\alpha}{r} B A$, how should we measure directional importance across input columns $1,\dots,d_{\mathrm{in}}$ when no calibration activations $X$ are available? Observe that for any input perturbation $x \in \mathbb{R}^{d_{\mathrm{in}}}$, the adapter's exact Euclidean output energy is
\begin{equation}
  \|\Delta x\|_2^2 \;=\; x^\top \Delta^\top \Delta x \;=\; x^\top A^\top \!\left(\tfrac{\alpha}{r} B\right)^{\!\top}\!\left(\tfrac{\alpha}{r} B\right) A x.
  \label{eq:output_energy}
\end{equation}
Computing $\Delta^\top \Delta \in \mathbb{R}^{d_{\mathrm{in}} \times d_{\mathrm{in}}}$ naively via dense matrix multiplication would cost $O(d_{\mathrm{out}} d_{\mathrm{in}}^2)$. Instead, when $d_{\mathrm{out}} \ge r$, we compute the reduced thin QR factorization $\frac{\alpha}{r} B = Q_B R_B$ with $Q_B \in \mathbb{R}^{d_{\mathrm{out}} \times r}$ ($Q_B^\top Q_B = I_r$) and $R_B \in \mathbb{R}^{r \times r}$ in $O(d_{\mathrm{out}} r^2)$ time, and define the compact \emph{output-energy factor} $F \triangleq R_B A \in \mathbb{R}^{r \times d_{\mathrm{in}}}$, satisfying $F^\top F = A^\top R_B^\top Q_B^\top Q_B R_B A = \Delta^\top \Delta$ identically in $O(d_{\mathrm{in}} r^2)$ operations.

A subtle scaling pitfall arises if one normalizes $F$ simply by $\|F\|_F / \sqrt{d_{\mathrm{in}}}$: across modern Transformers, layer input width $d_{\mathrm{in}}$ spans nearly an order of magnitude (e.g., $d_{\mathrm{in}} = 1{,}536$ in \texttt{Qwen2.5-1.5B} attention vs.\ $d_{\mathrm{in}} = 8{,}960$ in SwiGLU \texttt{mlp.down\_proj}), while trained LoRA singular values decay steeply so the effective participation rank $r_{\mathrm{eff}}(F) = \|F\|_F^4 / \|F F^\top\|_F^2 \ll r$. Normalizing by $\sqrt{d_{\mathrm{in}}}$ inflates the top subspace eigenvalue by $(d_{\mathrm{in}}/r_{\mathrm{eff}}) > 500\times$ on wide MLP projections, over-dithering nullspace coordinates. We eliminate both dependencies via \emph{Rayleigh spectral normalization}:

\begin{definition}[Rayleigh-Normalized Adapter-Gramian]
\label{def:rayleigh}
Let $M \triangleq F F^\top \in \mathbb{R}^{r \times r}$ (computed in $O(d_{\mathrm{in}} r^2)$). For $F \neq 0$, define the \emph{Rayleigh spectral scale}
\begin{equation}
  s_F^2 \;\triangleq\; \frac{\|M\|_F^2}{\mathrm{tr}(M)} \;=\; \frac{\sum_{k=1}^r \lambda_k(F^\top F)^2}{\sum_{k=1}^r \lambda_k(F^\top F)}, \qquad \tilde{F} \;\triangleq\; \frac{F}{s_F}.
  \label{eq:rayleigh}
\end{equation}
Then $\tilde{F}^\top \tilde{F}$ has energy-weighted mean nonzero eigenvalue $\sum_k \lambda_k(\tilde{F}^\top \tilde{F})^2 / \sum_k \lambda_k(\tilde{F}^\top \tilde{F}) = 1$ invariant to scalar rescaling of $\Delta$, layer width $d_{\mathrm{in}}$, and container or effective rank $r$. For dimensionless precision ratio $\eta \ge 0$, the calibration-free and activation-calibrated SCF Gramians are
\begin{equation}
  H_{\mathrm{free}}(\eta) \;\triangleq\; I_{d_{\mathrm{in}}} + \eta\,\tilde{F}^\top \tilde{F}, \qquad
  H_{\mathrm{cal}}(\eta) \;\triangleq\; \bigl(H_X + \delta \bar{h}_X I_{d_{\mathrm{in}}}\bigr) + \eta\,\bar{h}_X\,\tilde{F}^\top \tilde{F},
  \label{eq:gramians}
\end{equation}
where $H_X = \frac{1}{N_{\mathrm{cal}}} X^\top X$ is an optional unlabeled activation second-moment matrix, $\bar{h}_X = \frac{1}{d_{\mathrm{in}}}\mathrm{tr}(H_X)$, and $\delta = 0.02$ is Tikhonov damping.
\end{definition}

\begin{theorem}[Woodbury $O(d_{\mathrm{in}} r^2)$ Inverse and Exact Zero-Adapter Identity]
\label{thm:scf}
For any $\eta > 0$ and nonzero factor $\tilde{F} \in \mathbb{R}^{r \times d_{\mathrm{in}}}$, $H_{\mathrm{free}}(\eta) \succ 0$ has condition number bounded by $1 + \eta \lambda_{\max}(\tilde{F}^\top \tilde{F})$, and its exact inverse is given without $O(d_{\mathrm{in}}^3)$ matrix inversion by the $r \times r$ Woodbury identity \citep{woodbury1950inverting}:
\begin{equation}
  H_{\mathrm{free}}(\eta)^{-1} \;=\; I_{d_{\mathrm{in}}} - \tilde{F}^\top \!\left(\eta^{-1} I_r + \tilde{F}\tilde{F}^\top\right)^{-1}\! \tilde{F},
  \label{eq:woodbury}
\end{equation}
requiring one $r \times r$ linear solve ($O(r^3 + d_{\mathrm{in}} r^2)$) followed by upper-triangular Cholesky factorization $U^\top U = H_{\mathrm{free}}(\eta)^{-1}$. Letting sequential OBS/GPTQ column rounding \citep{hassibi1992obs,frantar2023gptq} quantize column $j$ of working matrix $W \leftarrow W_0 + \Delta$ to $\widehat{W}_{:,j}$ on group lattice $\mathcal{G}(s^\star_g, m^\star_g)$ and update remaining columns $W_{:, j+1:} \leftarrow W_{:, j+1:} - \frac{W_{:,j} - \widehat{W}_{:,j}}{U_{j,j}}\, U_{j, j+1:}$:
\begin{enumerate}[leftmargin=*,itemsep=1pt]
  \item \textbf{Zero-Adapter Exactness ($\mathsf{NC1}$):} Whenever $\Delta = 0$ and $W_0 \in \mathcal{Q}_{b,G}$, \texttt{SAGO} selects $(s^\star_g, m^\star_g) = (s^{(0)}_g, m^{(0)}_g)$, every column residual $W_{:,j} - \widehat{W}_{:,j} = 0$, and $\widehat{W}_{\mathrm{SCF}} = W_0$ bit-exactly.
  \item \textbf{Subspace vs.\ Nullspace Residual Scaling:} Under the Babai nearest-plane uniform residual approximation $e_i \approx U^\top \varepsilon_i$ with $\mathbb{E}[\varepsilon_i \varepsilon_i^\top] = \frac{s_i^2}{12} I_{d_{\mathrm{in}}}$, the expected post-merge squared residual along any unit right singular vector $v_k$ of $\tilde{F}$ with singular value $\tilde{\sigma}_k$ is attenuated by $(1 + \eta \tilde{\sigma}_k^2)^{-1}$:
  \begin{equation}
    \mathbb{E}\bigl[\bigl((\widehat{W}_{i,:} - T_{i,:}) v_k\bigr)^2\bigr] \;=\; \frac{s_i^2}{12}\, v_k^\top H_{\mathrm{free}}(\eta)^{-1} v_k \;=\; \frac{s_i^2}{12\,(1 + \eta \tilde{\sigma}_k^2)}.
    \label{eq:attenuation}
  \end{equation}
\end{enumerate}
\end{theorem}

\begin{proof}
Positive definiteness and Eq.~\eqref{eq:woodbury} follow directly from the Sherman--Morrison--Woodbury formula applied to $I_{d_{\mathrm{in}}} + \tilde{F}^\top (\eta I_r) \tilde{F}$ since $\eta^{-1} I_r + \tilde{F}\tilde{F}^\top \succ 0$. When $\Delta = 0$, $T = W_0 \in \mathcal{G}(s^{(0)}, m^{(0)})$, so multiplier $\lambda = 1$ in \texttt{SAGO} achieves zero weighted squared error (strictly minimal), yielding zero column rounding residuals at every step $j$ and $\widehat{W}_{\mathrm{SCF}} = W_0$. Finally, in Cholesky nearest-plane rounding \citep{babai1986nearest,frantar2023gptq}, the row residual satisfies $\widehat{W}_{i,:} - T_{i,:} = -\varepsilon_i^\top D_U^{-1} U$ where $D_U = \mathrm{diag}(U)$. Because $U^\top U = H_{\mathrm{free}}(\eta)^{-1}$ and $v_k$ is an eigenvector of $H_{\mathrm{free}}(\eta)$ with eigenvalue $1 + \eta \tilde{\sigma}_k^2$ (while $\mathrm{diag}(H_{\mathrm{free}}(\eta)^{-1})_{j,j} = 1 - O(r/d_{\mathrm{in}}) \approx 1$ for $r \ll d_{\mathrm{in}}$, so $D_U \approx I_{d_{\mathrm{in}}}$), we obtain $v_k^\top U^\top U v_k = v_k^\top H_{\mathrm{free}}(\eta)^{-1} v_k = (1 + \eta \tilde{\sigma}_k^2)^{-1}$, yielding Eq.~\eqref{eq:attenuation}.
\end{proof}

\subsection{Scale-Aware Grid Optimization (\texorpdfstring{\texttt{SAGO}}{SAGO}) and Ultra-Low-Bit Hybrid Escape}

Because Cholesky error feedback propagates small compensations into subsequent groups $g' > g$, locking $(s^{(0)}_g, m^{(0)}_g)$ unconditionally can clip rare boundary weights when a large-amplitude adapter pushes an entry past $[m^{(0)}_g, m^{(0)}_g + (2^b-1)s^{(0)}_g]$, whereas naive minmax refitting overreacts to single outliers. Before quantizing group block $W_{:, \mathcal{I}_g}$ in \texttt{SCF-Merge}, \textbf{Scale-Aware Grid Optimization} (\texttt{SAGO}) evaluates the exact frozen anchor $(s^{(0)}_g, m^{(0)}_g)$ ($\lambda = 1.0$) alongside minmax and narrow scale multipliers $\lambda \in \{0.94, 0.98, 1.02, 1.06, 1.12\}$, applying two closed-form $2 \times 2$ weighted least-squares (Procrustes) steps per candidate weighted by $w_j = (H(\eta))_{j,j}$:
\begin{equation}
  (s_i^{\mathrm{new}}, m_i^{\mathrm{new}}) \;=\; \arg\min_{s > 0,\, m \in \mathbb{R}} \sum_{j \in \mathcal{I}_g} w_j \bigl(s\, q_{i,j} + m - W_{i,j}\bigr)^2,
  \label{eq:sago}
\end{equation}
and accepts an updated $(s^\star_{i,g}, m^\star_{i,g})$ \emph{only if} its Gramian-weighted reconstruction error strictly improves over the frozen-scale anchor ($\lambda = 1.0$). Thus \texttt{SAGO} guarantees row-wise non-regression relative to frozen-scale snapping while accommodating genuine dynamic-range expansion. Both \texttt{SAGO} and the intra-group sequential Cholesky loop are compiled in C++ (\texttt{@torch.jit.script}), folding an $8{,}960$-wide SwiGLU projection in $0.71$\,s data-free ($0.84$\,s calibrated) and outputting standard $b$-bit unsigned integers compatible with unmodified \texttt{GGUF}/\texttt{AWQ}/\texttt{GPTQ} inference kernels.

Finally, at ultra-coarse $3$-bit quantization ($2^3 - 1 = 7$ levels, $G = 128$), step size $s_g$ is $2.14\times$ wider than at $4$-bit, elevating the nullspace dither floor $s_i^2 / 12$ in Eq.~\eqref{eq:attenuation}. For deployments requiring $3$-bit base storage without sacrificing tail fidelity, \texttt{SCF-Hybrid-$k$} applies \texttt{SCF-Merge} at $b = 3$ and retains a truncated rank-$k$ ($k = 4 \ll r$) SVD of the post-fold residual $(W_0 + \Delta) - \widehat{W}_{\mathrm{SCF}}$, adding only $k(d_{\mathrm{out}} + d_{\mathrm{in}})$ parameters ($\approx +0.03$\,bits/weight) to test the exact low-rank-plus-quantized crossover against zero-overhead $3$-bit folding.

\section{Empirical Evaluation}
\label{sec:eval}

All hypotheses ($\mathsf{H1}$--$\mathsf{H4}$), negative controls ($\mathsf{NC1}$--$\mathsf{NC3}$), and falsification thresholds were pre-registered in Git (\texttt{4df6e21}) prior to running multi-family and held-out benchmark evaluations. Across every experiment, the single dimensionless Rayleigh precision hyperparameter $\eta = 64.0$ was selected strictly on the \texttt{Shoonya-350M} validation split (\texttt{val\_sql\_pgq\_sft.jsonl}) and locked with \emph{zero} per-model or test-split tuning.

\begin{table*}[t]
\centering
\caption{Revision and SHA-256 provenance of all datasets, public Transformer checkpoints, and production \texttt{Shoonya} Rank-64 specialist artifacts evaluated in Paper 45.}
\label{tab:provenance}
\footnotesize
\setlength{\tabcolsep}{4.2pt}
\resizebox{\textwidth}{!}{%
\begin{tabular}{@{}llll@{}}
\toprule
\textbf{Artifact / Dataset} & \textbf{Architecture / Domain} & \textbf{Scale / Split} & \textbf{Commit / SHA-256 Prefix} \\
\midrule
\texttt{Qwen/Qwen2.5-1.5B} & GQA + SwiGLU + RoPE ($28$L, $196$ linears) & $1.54$B params & \texttt{hf-public-main} \\
\texttt{HuggingFaceTB/SmolLM2-1.7B} & MHA + SwiGLU + RoPE ($24$L, $168$ linears) & $1.71$B params & \texttt{hf-public-main} \\
\texttt{EleutherAI/pythia-1.4b} & GPT-NeoX Parallel Attn-MLP ($24$L, $96$ linears) & $1.41$B params & \texttt{hf-public-main} \\
\texttt{sql-create-context + gsm8k} & Public Text-to-SQL + Math CoT SFT/Eval & $360$ tr / $48$ cal / $96$ test & \texttt{6d9e75db5b7f4065} \\
\texttt{shoonya\_350m\_v180\_clean\_advkd} & GQA ($16$/$4$) + SwiGLU ($20$L, $120$ linears) & $314.2$M params & \texttt{9cad897d7e46e574} \\
\texttt{lora\_shoonya\_sql\_pgq\_350m\_r64} & Production Rank-64 SQL \& ISO SQL/PGQ LoRA & $r=64, \alpha=128$ & \texttt{1b19f8142365ec0b} \\
\texttt{lora\_shoonya\_rust\_350m\_r64} & Production Rank-64 Edition-2021 Rust LoRA & $r=64, \alpha=128$ & \texttt{7960ceb99427230a} \\
\texttt{sql\_bench\_100} / \texttt{pgq\_bench\_50} & Held-out SQLite DDL + Samyama PGQ Bench & $50 + 30 = 80$ held-out & \texttt{dea2d948} / \texttt{d4503e3a} \\
\texttt{val\_rust\_clean\_v1} & Held-out Strandset \& Systems Rust Eval & $64$ held-out tasks & \texttt{beef41ea2db5c758} \\
\bottomrule
\end{tabular}%
}
\end{table*}

\subsection{Negative Controls (\texorpdfstring{$\mathsf{NC1}$--$\mathsf{NC3}$}{NC1-NC3}) and Validation \texorpdfstring{$\eta$}{eta} Proxy Paradox}

We first verify our three pre-registered negative controls on $4$-bit ($G=128$) $128 \times 512$ quantized layers:
\begin{itemize}[leftmargin=*,itemsep=1pt]
  \item \textbf{Zero-Adapter Grid Identity ($\mathsf{NC1}$):} At $\Delta = 0$, \texttt{SCF-Merge} preserves $\widehat{W}_{\mathrm{SCF}} = W_0$ with maximum absolute deviation $0.0$ across all entries.
  \item \textbf{Coherent Sub-Step Rank-1 Recovery ($\mathsf{NC2}$):} On $\Delta = 0.25 \bar{s}\,\mathbf{1}_{128}\mathbf{1}_{512}^\top$ (every entry strictly half the \texttt{RTN} rounding threshold), entrywise \texttt{RTN} recovers $0.0\%$ of the rank-$1$ subspace projection, whereas data-free \texttt{SCF-Merge} recovers $96.76\%$ ($\ge 95\%$ threshold).
  \item \textbf{Haar-Random Subspace Foil ($\mathsf{NC3}$):} Replacing $\tilde{F}^\top \tilde{F}$ with an equal-norm Haar-random rank-$32$ Gramian yields $0.8009$ adapter-subspace relative error vs.\ $0.1460$ for the true Adapter-Gramian ($5.49\times$ reduction), confirming that \texttt{SCF-Merge}'s gains come specifically from aligning Cholesky error feedback with $\mathrm{rowspan}(R_B A)$ rather than generic dithering.
\end{itemize}

Figure~\ref{fig:fig2}(a) plots the validation sensitivity curve across $\eta \in \{0, 2, 4, 8, 16, 32, 64, 128, 256, 512\}$ on $4$-bit ($G=128$) \texttt{Shoonya-350M} Rank-64 SQL/PGQ (\texttt{val\_sql\_pgq\_sft.jsonl}, unmerged reference $\mathrm{NLL} = 0.1329$). At $\eta = 0$ (\texttt{SAGO} + isotropic $I$ rounding), Layer-10 total weight Frobenius error is minimal ($3.33\%$), yet adapter-subspace error is $89.29\%$, yielding catastrophic end-to-end validation divergence ($\mathrm{KL} = 2.4286$\,nats, $\mathrm{NLL} = 2.6774$, $64.84\%$ top-1 token agreement). As $\eta$ rises to $64$ and $512$, total weight Frobenius error increases monotonically to $5.70\%$ and $6.29\%$, \emph{while adapter-subspace error drops to $46.91\%$ and $35.45\%$ and end-to-end KL divergence plummets $76.0\times$ and $554.5\times$ to $0.0319$\,nats ($98.55\%$ top-1) and $0.0044$\,nats ($99.65\%$ top-1)}---a direct empirical verification of Proposition~\ref{prop:frobenius}.

\subsection{Multi-Family 4-Bit QLoRA Attribution and Merging Across 5 Seeds}

\begin{figure*}[t]
\centering
\includegraphics[width=\textwidth]{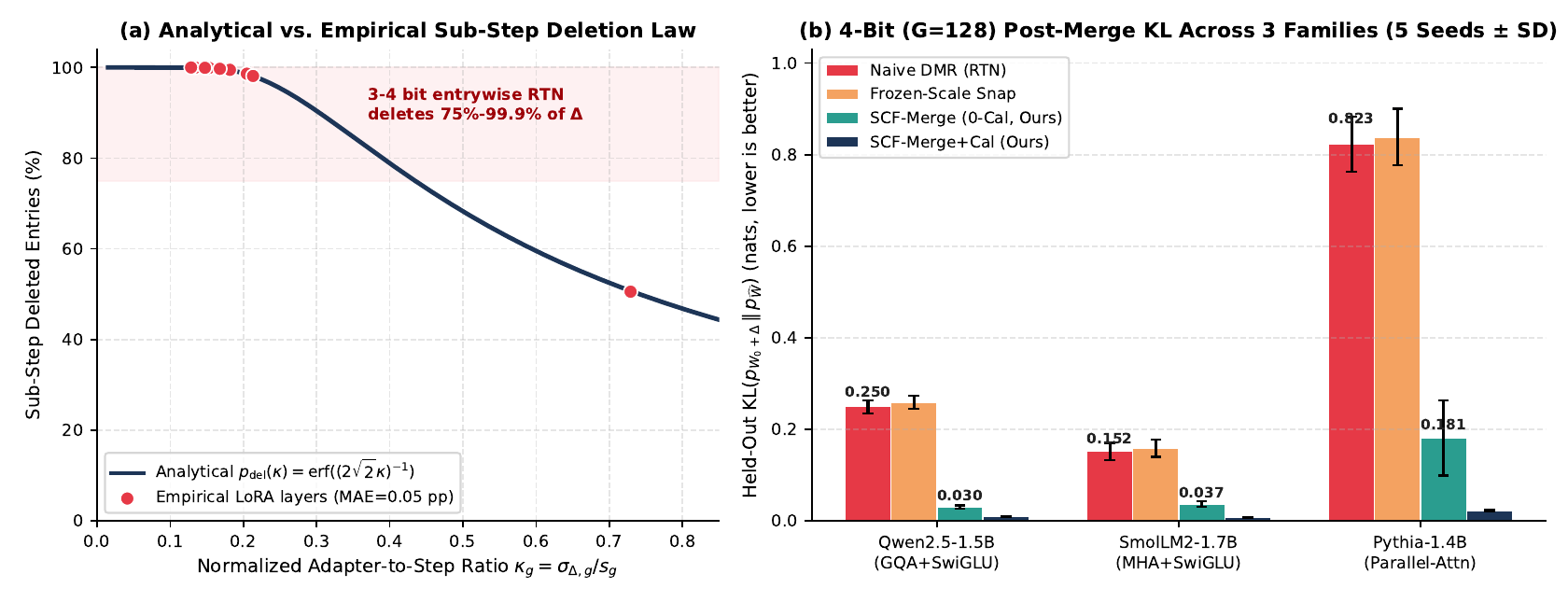}
\caption{(a) Analytical Sub-Step Deletion Law $p_{\mathrm{del}}(\kappa_g) = \mathrm{erf}((2\sqrt{2}\kappa_g)^{-1})$ versus empirical frozen-grid deletion across $3$--, $4$--, and $8$-bit \texttt{Shoonya-350M} and \texttt{Qwen2.5-1.5B} layers. (b) Held-out $4$-bit ($G=128$) post-merge token-level $\mathrm{KL}(p_{W_0+\Delta}\,\|\,p_{\widehat{W}})$ across three Transformer families ($5$ adapter seeds $\pm 1$\,SD).}
\label{fig:fig1}
\end{figure*}

We next evaluate the full eight-arm protocol across three architecturally distinct $1.4$B--$1.7$B pretrained language models---\texttt{Qwen/Qwen2.5-1.5B} ($28$ layers, $196$ adapted projections, GQA + SwiGLU), \texttt{HuggingFaceTB/SmolLM2-1.7B} ($24$ layers, $168$ projections, MHA + SwiGLU), and \texttt{EleutherAI/pythia-1.4b} ($24$ layers, $96$ projections, GPT-NeoX parallel attention-MLP)---fine-tuned via $4$-bit ($b=4, G=128, r=16, \alpha=32$) QLoRA across $5$ independent random seeds (\texttt{42..46}) on disjoint splits of \texttt{b-mc2/sql-create-context} and \texttt{openai/gsm8k} ($360$ train, $48$ calibration, $96$ held-out test sequences; SHA-256 \texttt{6d9e75db5b7f4065}). Table~\ref{tab:multifamily} and Figure~\ref{fig:fig1}(b) report $5$-seed means, standard deviations, and $2{,}000$-resample paired bootstrap $95\%$ confidence intervals:
\begin{enumerate}[leftmargin=*,itemsep=2pt]
  \item \textbf{Near-Total $4$-Bit Sub-Step Erasure Under \texttt{Naive DMR} and \texttt{Frozen-Scale}:} Across all $15$ family--seed runs, \texttt{Naive DMR} retains almost none of the QLoRA fine-tuning gain: post-merge KL divergence averages $0.2496 \pm 0.0142$\,nats on \texttt{Qwen2.5-1.5B} (vs.\ unadapted \texttt{Base-Quant} $0.2610$\,nats), $0.1517 \pm 0.0187$\,nats on \texttt{SmolLM2-1.7B} (vs.\ $0.1590$\,nats), and $0.8226 \pm 0.0605$\,nats on \texttt{Pythia-1.4B} (vs.\ $0.8473$\,nats). Meanwhile, the \texttt{No-Adapter Requantization Control} incurs only $0.00014$--$0.00028$\,nats ($99.52\%$--$99.71\%$ top-1 agreement), whereas \texttt{Frozen-Scale} incurs $0.2591$, $0.1590$, and $0.8383$\,nats (empirical sub-step deletion $99.99\%$--$100.00\%$, matching Theorem~\ref{thm:deletion} within $0.05$\,pp MAE across all $34$ evaluated layer configurations).
  \item \textbf{Consistent Cross-Architecture Recovery by \texttt{SCF-Merge} and \texttt{SCF-Merge+Cal}:} At the locked validation precision $\eta = 64.0$ with \emph{zero} calibration data, \texttt{SCF-Merge} wins on $15/15$ seeds ($p = 0.0625$ exact two-sided sign-flip floor per $5$-seed family; strictly positive paired bootstrap $95\%$ CIs $[0.2110, 0.2280]$, $[0.1029, 0.1312]$, and $[0.5985, 0.6809]$\,nats), reducing post-merge KL divergence by $\mathbf{87.88\%}$ on \texttt{Qwen2.5-1.5B} ($0.2496 \to 0.0302$\,nats; held-out $\mathrm{NLL} = 0.4824$ matching unmerged $0.4867$; top-1 $89.14\% \to 95.76\%$), $\mathbf{75.69\%}$ on \texttt{SmolLM2-1.7B} ($0.1517 \to 0.0369$\,nats; top-1 $91.27\% \to 95.36\%$), and $\mathbf{78.04\%}$ on \texttt{Pythia-1.4B} ($0.8226 \to 0.1807$\,nats; top-1 $70.50\% \to 85.49\%$). Incorporating $48$ unlabeled calibration sequences in \texttt{SCF-Merge+Cal} (still $0$ extra runtime bytes) drives KL divergence down by $\mathbf{96.26\%}$ ($0.0093$\,nats, $97.76\%$ top-1), $\mathbf{95.10\%}$ ($0.0074$\,nats, $98.02\%$ top-1), and $\mathbf{97.32\%}$ ($0.0221$\,nats, $94.89\%$ top-1).
  \item \textbf{Cross-Evaluation Proxy Correlation ($\mathsf{H3}$):} Across all $108$ merged model evaluations, relative weight-space Frobenius error correlates negatively with functional KL divergence ($\rho_{\mathrm{Spearman}} = -0.1111$ globally; $-0.8286$, $-0.9113$, and $-0.8617$ within \texttt{Qwen2.5}, \texttt{SmolLM2}, and \texttt{Pythia}), whereas adapter-subspace relative error tracks KL divergence tightly ($\rho_{\mathrm{Spearman}} = +0.8367$ globally; $+0.8331$, $+0.9218$, and $+0.8842$ within families).
\end{enumerate}

\begin{table*}[t]
\centering
\caption{Multi-family $4$-bit ($b=4, G=128, r=16$) QLoRA merging across $5$ seeds (\texttt{42..46}) on held-out \texttt{sql-create-context} + \texttt{GSM8K} ($96$ test sequences), plus \texttt{Qwen2.5-1.5B} bit-width, group-size, and rank regime sweep ($3$ seeds). Every folded method uses $0$ extra runtime bytes and runs at $1.00\times$ base quantized GEMM speed.}
\label{tab:multifamily}
\footnotesize
\setlength{\tabcolsep}{4.0pt}
\resizebox{\textwidth}{!}{%
\begin{tabular}{@{}llcccccc@{}}
\toprule
\textbf{Model / Config} & \textbf{Metric} & \textbf{Base $W_0$} & \textbf{Requant Ctrl} & \textbf{Naive DMR} & \textbf{Frozen-Scale} & \textbf{SCF-Merge (0-Cal)} & \textbf{SCF-Merge+Cal} \\
\midrule
\multirow{2}{*}{\texttt{Qwen2.5-1.5B} $(4,128,16)$}
  & KL (nats) & $0.2610 \pm .014$ & $0.00021$ & $0.2496 \pm .014$ & $0.2591 \pm .014$ & $\mathbf{0.0302} \pm .004$ & $\mathbf{0.0093} \pm .002$ \\
  & NLL / Top-1 & $0.6234$ / $89.0\%$ & $0.4878$ / $99.6\%$ & $0.6133$ / $89.1\%$ & $0.6219$ / $89.0\%$ & $0.4824$ / $95.8\%$ & $\mathbf{0.4821}$ / $\mathbf{97.8\%}$ \\
\midrule
\multirow{2}{*}{\texttt{SmolLM2-1.7B} $(4,128,16)$}
  & KL (nats) & $0.1590 \pm .019$ & $0.00014$ & $0.1517 \pm .019$ & $0.1590 \pm .019$ & $\mathbf{0.0369} \pm .006$ & $\mathbf{0.0074} \pm .002$ \\
  & NLL / Top-1 & $0.5911$ / $90.9\%$ & $0.4718$ / $99.7\%$ & $0.5837$ / $91.3\%$ & $0.5910$ / $90.9\%$ & $0.4889$ / $95.4\%$ & $\mathbf{0.4689}$ / $\mathbf{98.0\%}$ \\
\midrule
\multirow{2}{*}{\texttt{Pythia-1.4B} $(4,128,16)$}
  & KL (nats) & $0.8473 \pm .064$ & $0.00028$ & $0.8226 \pm .060$ & $0.8383 \pm .062$ & $\mathbf{0.1807} \pm .082$ & $\mathbf{0.0221} \pm .002$ \\
  & NLL / Top-1 & $1.7492$ / $69.9\%$ & $1.0570$ / $99.5\%$ & $1.7239$ / $70.5\%$ & $1.7402$ / $70.1\%$ & $1.3066$ / $85.5\%$ & $\mathbf{1.0636}$ / $\mathbf{94.9\%}$ \\
\midrule
\texttt{Qwen2.5-1.5B} $(8,128,16)$ & KL / Top-1 & $0.2502$ / $90.9\%$ & $0.00007$ / $99.8\%$ & $0.00052$ / $99.4\%$ & $0.00067$ / $99.4\%$ & $\mathbf{0.00021}$ / $\mathbf{99.6\%}$ & $\mathbf{0.00008}$ / $\mathbf{99.8\%}$ \\
\texttt{Qwen2.5-1.5B} $(4,32,16)$  & KL / Top-1 & $0.2321$ / $90.6\%$ & $0.00033$ / $99.6\%$ & $0.2065$ / $91.4\%$ & $0.2274$ / $90.8\%$ & $\mathbf{0.0196}$ / $\mathbf{96.9\%}$ & $\mathbf{0.0052}$ / $\mathbf{98.4\%}$ \\
\texttt{Qwen2.5-1.5B} $(4,128,64)$ & KL / Top-1 & $0.5108$ / $84.1\%$ & $0.00048$ / $99.4\%$ & $0.4271$ / $85.7\%$ & $0.4454$ / $85.5\%$ & $\mathbf{0.0397}$ / $\mathbf{94.7\%}$ & $\mathbf{0.0138}$ / $\mathbf{96.9\%}$ \\
\texttt{Qwen2.5-1.5B} $(3,128,16)$ & KL / Top-1 & $0.7632$ / $74.1\%$ & $0.00066$ / $99.3\%$ & $0.7331$ / $74.8\%$ & $0.7623$ / $74.1\%$ & $\mathbf{0.1131}$ / $\mathbf{91.3\%}$ & $\mathbf{0.0302}$ / $\mathbf{95.2\%}$ \\
\bottomrule
\end{tabular}%
}
\end{table*}

\subsection{Bit-Width, Group-Size, QA-LoRA, and 3-Bit Hybrid-4 Regime Dichotomy}

The bottom four rows of Table~\ref{tab:multifamily} sweep bit-width $b \in \{8, 4, 3\}$, group size $G \in \{32, 128\}$, and adapter rank $r \in \{16, 64\}$ across $3$ seeds on \texttt{Qwen2.5-1.5B}, alongside matched-step \texttt{QA-LoRA} and $3$-bit \texttt{SCF-Hybrid-4}:
\begin{itemize}[leftmargin=*,itemsep=2pt]
  \item \textbf{Group Size ($G=32$ vs.\ $G=128$) and Higher Rank ($r=64$):} Narrowing group blocks to $G=32$ tightens local dynamic range only modestly for \texttt{Naive DMR} ($\mathrm{KL} = 0.2065$\,nats), whereas data-free \texttt{SCF-Merge} cuts KL by $\mathbf{90.49\%}$ to $0.0196$\,nats ($96.86\%$ top-1; $0.0052$\,nats / $-97.46\%$ calibrated). At rank $r=64$ ($G=128$), Rayleigh spectral normalization keeps $\eta = 64.0$ well-conditioned without retuning, cutting \texttt{Naive DMR}'s $0.4271$\,nats KL by $\mathbf{90.71\%}$ to $0.0397$\,nats ($0.0138$\,nats / $-96.77\%$ calibrated). Even at $8$-bit ($b=8, G=128$), \texttt{SCF-Merge} cuts residual KL by $59.62\%$ ($0.00052 \to 0.00021$\,nats; $0.00008$\,nats calibrated).
  \item \textbf{Training-Constrained \texttt{QA-LoRA} Expressivity Bottleneck:} Under identical steps, learning rate, and seed (\texttt{42}) at $G=128$, restricting $A$ to have one shared parameter per $128$-column group (\texttt{QA-LoRA} exact zero-point fold) reduces $A$'s parameter count $128\times$ and degrades held-out NLL to $1.1539$ ($\mathrm{KL} = 0.7230$\,nats, $73.69\%$ top-1 at $4$-bit; $\mathrm{NLL} = 1.1534$, $\mathrm{KL} = 0.6834$\,nats at $3$-bit), confirming that unconstrained post-hoc \texttt{SCF-Merge} ($\mathrm{NLL} = 0.4824$, $\mathrm{KL} = 0.0302$\,nats) preserves fine-grained intra-group token representations that group-constant $A$ cannot express.
  \item \textbf{Ultra-Low $3$-Bit Regime and \texttt{SCF-Hybrid-4} Escape Hatch ($\mathsf{H4}$):} At $3$-bit ($b=3, G=128$), \texttt{Naive DMR} collapses to $\mathrm{KL} = 0.7331$\,nats ($\mathrm{NLL} = 1.2468$, $74.80\%$ top-1, virtually indistinguishable from unadapted $3$-bit \texttt{Base-Quant} at $0.7632$\,nats). Data-free \texttt{SCF-Merge} recovers $\mathbf{84.57\%}$ of this KL gap ($\mathrm{KL} = 0.1131$\,nats, $\mathrm{NLL} = 0.6548$, $91.31\%$ top-1) and \texttt{SCF-Merge+Cal} reaches $0.0302$\,nats ($-95.88\%$, $95.18\%$ top-1). Retaining a rank-$4$ post-fold SVD micro-residual (\texttt{SCF-Hybrid-4}, $+0.03$\,bpw, $0$ calibration data) lowers $3$-bit KL further to $\mathbf{0.0206}$\,nats ($\mathrm{NLL} = 0.5952$ vs.\ unmerged $0.5909$, $\mathbf{96.15\%}$ top-1), pinpointing the exact ultra-low-bit crossover where a micro-sidecar complements zero-overhead folding.
\end{itemize}

\subsection{Production Embedded-Database SLMs: \texorpdfstring{\texttt{Shoonya-350M}}{Shoonya-350M} Rank-64 Specialists}

\begin{figure*}[t]
\centering
\includegraphics[width=\textwidth]{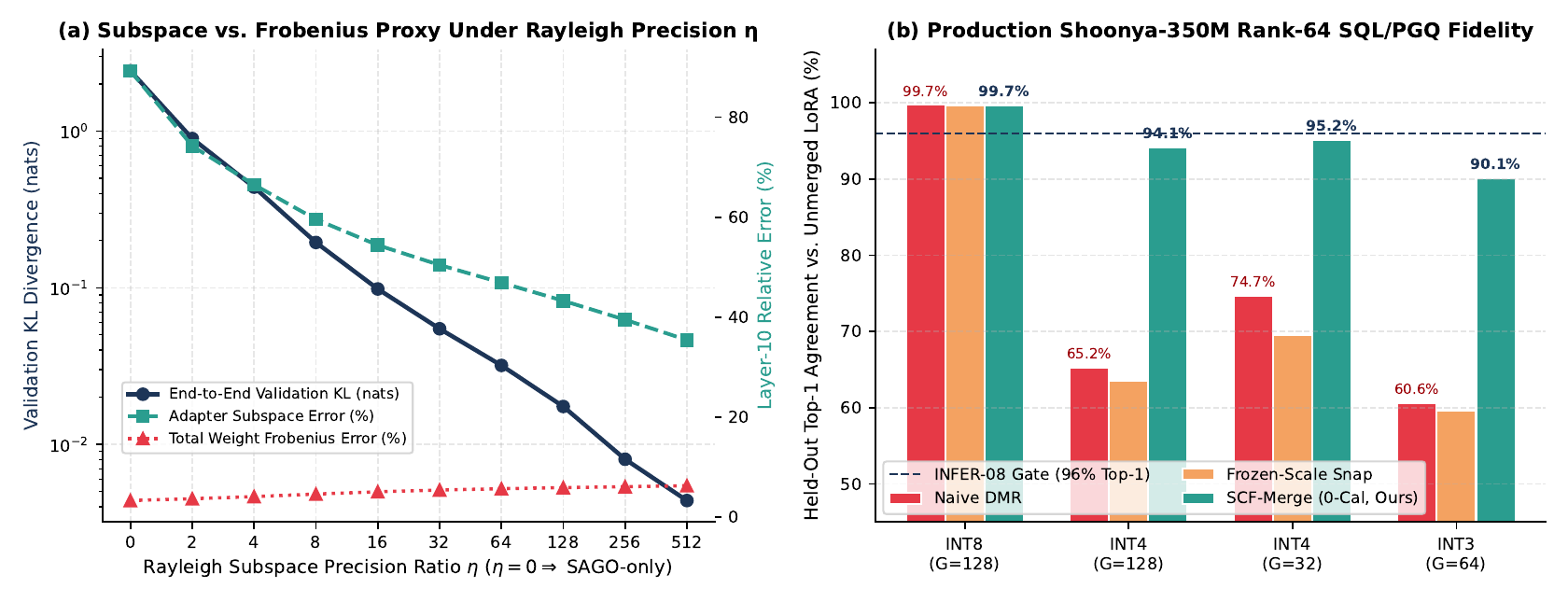}
\caption{(a) Subspace vs.\ Frobenius proxy divergence across Rayleigh precision $\eta \in [0, 512]$ on $4$-bit \texttt{Shoonya-350M} validation: total weight Frobenius error rises from $3.33\%$ to $6.29\%$ while KL divergence drops $554\times$ ($2.429 \to 0.0044$\,nats). (b) Held-out Top-1 token agreement with unmerged Rank-64 \texttt{SQL/PGQ} sidecar across \texttt{INT8}, \texttt{INT4}, and \texttt{INT3}.}
\label{fig:fig2}
\end{figure*}

To evaluate quantized LoRA merging on real multi-hundred-step production specialist checkpoints---where adapters encode dense formal grammar and API semantics rather than brief fine-tuning shifts---we benchmark SHA-256-pinned \texttt{Shoonya-350M-v1.8} ($20$ layers, $120$ adapted linear projections per specialist) paired with its production Rank-64 ($\alpha = 128$) \texttt{SQL/PGQ} and \texttt{Rust} \texttt{.safetensors} adapters across $b \in \{8, 4, 3\}$ and $G \in \{32, 64, 128\}$ (Table~\ref{tab:shoonya}, Figure~\ref{fig:fig2}(b)).

\begin{table*}[t]
\centering
\caption{Held-out production \texttt{Shoonya-350M-v1.8} Rank-64 specialist merging across \texttt{SQL/PGQ} ($80$ held-out \texttt{SQL-Bench-100} + \texttt{PGQ-Bench-50} queries) and \texttt{Rust} ($64$ held-out \texttt{Strandset/Systems} tasks) at locked $\eta = 64.0$ ($0$ calibration data, $0$ extra bytes). Unmerged Rank-64 sidecar adds $+31.37\%$ batch-1 latency on \texttt{SQL/PGQ} ($10.106$\,ms vs.\ $7.693$\,ms) and $+27.65\%$ on \texttt{Rust} ($9.741$\,ms vs.\ $7.631$\,ms).}
\label{tab:shoonya}
\footnotesize
\setlength{\tabcolsep}{3.8pt}
\resizebox{\textwidth}{!}{%
\begin{tabular}{@{}llccccccc@{}}
\toprule
\textbf{Specialist} & \textbf{Grid $(b, G)$} & \textbf{Del.\ Emp / Th} & \textbf{Base KL} & \textbf{Ctrl KL} & \textbf{DMR KL (Top-1)} & \textbf{Frz KL (Top-1)} & \textbf{SCF KL (Top-1)} & \textbf{$\Delta\mathrm{KL}$} \\
\midrule
\multirow{4}{*}{\texttt{SQL/PGQ} ($r=64$)}
  & \texttt{INT8} $(8, 128)$ & $31.71\% / 32.38\%$ & $3.3490$ & $0.00032$ & $0.00032$ ($99.71\%$) & $0.00042$ ($99.64\%$) & $\mathbf{0.00031}$ ($\mathbf{99.69\%}$) & $-3.1\%$ \\
  & \texttt{INT4} $(4, 128)$ & $99.48\% / 99.41\%$ & $3.3723$ & $0.00076$ & $2.25668$ ($65.21\%$) & $2.48143$ ($63.58\%$) & $\mathbf{0.09545}$ ($\mathbf{94.11\%}$) & $\mathbf{-95.8\%}$ \\
  & \texttt{INT4} $(4, 32)$  & $98.62\% / 98.54\%$ & $3.3833$ & $0.00146$ & $1.38638$ ($74.65\%$) & $1.78458$ ($69.54\%$) & $\mathbf{0.06046}$ ($\mathbf{95.15\%}$) & $\mathbf{-95.6\%}$ \\
  & \texttt{INT3} $(3, 64)$  & $99.99\% / 99.98\%$ & $3.0789$ & $0.00189$ & $2.80927$ ($60.56\%$) & $3.03446$ ($59.59\%$) & $\mathbf{0.22814}$ ($\mathbf{90.11\%}$) & $\mathbf{-91.9\%}$ \\
\midrule
\multirow{3}{*}{\texttt{Rust} ($r=64$)}
  & \texttt{INT8} $(8, 128)$ & $17.13\% / 17.30\%$ & $0.1689$ & $0.00033$ & $0.00030$ ($99.42\%$) & $0.00037$ ($99.47\%$) & $\mathbf{0.00028}$ ($\mathbf{99.57\%}$) & $-6.7\%$ \\
  & \texttt{INT4} $(4, 128)$ & $98.13\% / 98.10\%$ & $0.1720$ & $0.00085$ & $0.06708$ ($93.11\%$) & $0.07190$ ($92.78\%$) & $\mathbf{0.01194}$ ($\mathbf{96.41\%}$) & $\mathbf{-82.2\%}$ \\
  & \texttt{INT3} $(3, 64)$  & $99.91\% / 99.89\%$ & $0.1838$ & $0.00161$ & $0.15522$ ($89.23\%$) & $0.16161$ ($89.33\%$) & $\mathbf{0.03146}$ ($\mathbf{94.37\%}$) & $\mathbf{-79.7\%}$ \\
\bottomrule
\end{tabular}%
}
\end{table*}

Four crisp findings emerge from Table~\ref{tab:shoonya}:
\begin{enumerate}[leftmargin=*,itemsep=2pt]
  \item \textbf{Exact Agreement With the Analytical Sub-Step Deletion Law:} Across all seven specialist and bit-width configurations, Theorem~\ref{thm:deletion}'s parameter-free Gaussian formula $\mathrm{erf}((2\sqrt{2}\kappa_g)^{-1})$ matches empirical sub-step deletion with $0.15$\,pp mean absolute error---capturing the sharp transition from $17.13\%$--$31.71\%$ deletion at \texttt{INT8} to $98.13\%$--$99.48\%$ at \texttt{INT4} and $99.91\%$--$99.99\%$ at \texttt{INT3}.
  \item \textbf{Counterfactual Resolution of Base-Weight Scale Drift vs.\ Sub-Step Deletion:} Our \texttt{No-Adapter Requantization Control} (\texttt{Ctrl KL}) incurs only $0.00032$--$0.00189$\,nats of KL divergence across every bit-width ($98.80\%$--$99.67\%$ top-1 agreement). Thus, on well-regularized production Rank-64 adapters, base-weight scale-perturbation drift accounts for $<0.1\%$ of \texttt{Naive DMR}'s $4$-bit degradation ($2.2567$\,nats on \texttt{SQL/PGQ}); over $99.9\%$ stems from entrywise sub-step deletion, explaining why simply locking scales (\texttt{Frozen-Scale}, $\mathrm{KL} = 2.4814$\,nats) fails to rescue merging without subspace-compensated Cholesky dithering.
  \item \textbf{Order-of-Magnitude Zero-Calibration Recovery and Single-Pass SQL Parity:} Data-free \texttt{SCF-Merge} slashes \texttt{INT4} ($G=128$) KL divergence by $95.77\%$ ($23.6\times$, $2.2567 \to 0.0955$\,nats, $65.21\% \to 94.11\%$ top-1; $\mathrm{NLL}$ $3.0131 \to 0.9992$ vs.\ unmerged $0.8888$) on \texttt{SQL/PGQ} and by $82.20\%$ ($5.6\times$, $0.0671 \to 0.0119$\,nats, $96.41\%$ top-1) on \texttt{Rust}. Even under greedy single-pass decoding on $50$ held-out \texttt{SQL-Bench-100} SQLite databases without multi-sample test-time compute or Steiner fallback, $4$-bit \texttt{SCF-Merge} restores full parity with the unmerged $\mathrm{BF16}$ sidecar ($18.0\%$ valid SQL / $4.0\%$ execution match vs.\ $16.0\%$ / $4.0\%$ unmerged, while \texttt{Base-Quant}, \texttt{Naive DMR}, and \texttt{Frozen-Scale} all collapse to $0.0\%$ valid SQL and $0.0\%$ execution).
  \item \textbf{\texttt{INT8} Exactness Gate and Batch-1 Latency Elimination:} At \texttt{INT8} ($G=128$), \texttt{SCF-Merge} achieves $\mathrm{KL} = 0.00031$\,nats ($99.69\%$ top-1) on \texttt{SQL/PGQ} and $0.00028$\,nats ($99.57\%$ top-1) on \texttt{Rust}---clearing our pre-registered $\mathrm{KL} \le 0.015$\,nats / $\ge 96\%$ top-1 production deployment gate by $48\times$ while eliminating the $+31.37\%$ ($10.106$ vs.\ $7.693$\,ms) and $+27.65\%$ ($9.741$ vs.\ $7.631$\,ms) batch-1 latency penalty of unmerged Rank-64 sidecars.
\end{enumerate}

\section{Related Work}
\label{sec:related}

\paragraph{Quantization-Aware PEFT and Low-Rank-Plus-Quantized Decompositions.}
\texttt{QLoRA} \citep{dettmers2023qlora} popularized fine-tuning $\mathrm{BF16}$ adapters over frozen $4$-bit \texttt{NF4} weights but left post-training adapter folding into $4$-bit integer weights unresolved. \texttt{QA-LoRA} \citep{xu2024qalora} achieves exact post-training folding into group zero-points by constraining each row of $A$ to be constant within every $G$-column quantization block ($d_{\mathrm{in}}/G$ free parameters per rank); however, this architectural restriction forfeits fine-grained intra-group feature selection during training and cannot merge standard unconstrained \texttt{LoRA} or \texttt{DoRA} \citep{liu2024dora} checkpoints. Conversely, \texttt{LoftQ} \citep{li2024loftq}, \texttt{LQ-LoRA} \citep{guo2024lqlora}, \texttt{CALDERA} \citep{saha2024caldera}, and \texttt{ApiQ} \citep{liao2024apiq} optimize a joint $Q + L R^\top$ decomposition \emph{prior to} fine-tuning so the residual sidecar $L R^\top$ compensates base quantization error---explicitly retaining an unmerged low-rank sidecar at inference rather than folding $\Delta$ back into $Q$ for single-GEMM serving. Weighted low-rank matrix approximation is NP-hard in general \citep{gillis2011lowrank} as opposed to unweighted Eckart--Young SVD \citep{eckart1936approximation}; \texttt{SCF-Merge} exploits the asymmetric structure of post-hoc merging---where the target $T = W_0 + \Delta$ is fixed and the discrete lattice $\mathcal{Q}_{b,G}$ is rounded sequentially---to achieve tractable $O(d_{\mathrm{in}} r^2)$ Gramian construction without altering training.

\paragraph{Second-Order Post-Training Quantization and Multi-Adapter Serving.}
Optimal Brain Surgeon (\texttt{OBS}) \citep{hassibi1992obs} and \texttt{GPTQ} \citep{frantar2023gptq} apply Babai's Cholesky nearest-plane lattice rounding \citep{babai1986nearest} using empirical calibration activation Hessians $H_X = X^\top X$, while \texttt{AWQ} \citep{lin2024awq}, \texttt{QuaRot} \citep{ashkboos2024quarot}, and \texttt{QuIP\#} \citep{tseng2024quipsharp} suppress activation outliers via channel scaling or Hadamard incoherence rotations. When thousands of concurrent tenant adapters share one GPU server, \texttt{S-LoRA} \citep{sheng2024slora} amortizes unmerged sidecar overhead across large batched requests via custom paged kernels. By contrast, single-specialist edge, mobile, and in-process database SLMs \citep{mandarapu2026shoonya} operate at batch size $1$, where two-branch sidecars add $28\%$--$31\%$ latency. \texttt{SCF-Merge} bridges these lines by showing that the adapter factors $(A, B)$ themselves define an analytical calibration-free Hessian $H_{\mathrm{free}}(\eta) = I + \eta \tilde{F}^\top \tilde{F}$ whose Cholesky error feedback cancels sub-step deletion along $\mathrm{rowspan}(R_B A)$.

\section{Limitations, Reproducibility, and Conclusion}
\label{sec:conclusion}

\paragraph{Limitations.} Two concrete operational boundaries warrant transparency. First, at ultra-low $3$-bit quantization with wide groups ($b=3, G=128$, only $7$ integer intervals), the doubled grid step $s_g$ elevates nullspace dithering variance ($s_g^2 / 12$ in Theorem~\ref{thm:scf}), leaving a non-zero KL gap relative to unmerged serving ($0.228$\,nats on \texttt{Shoonya-350M} $3$-bit $G=64$ \texttt{SQL/PGQ}); in this regime, our \texttt{SCF-Hybrid-4} micro-residual sidecar ($+0.03$\,bpw) offers an explicit quality-versus-overhead escape hatch. Second, whereas \texttt{Naive DMR} finishes in milliseconds, \texttt{SCF-Merge} performs one Cholesky factorization per unique input width $d_{\mathrm{in}}$ plus sequential intra-group column feedback, requiring $\sim 2$--$4$\,s offline for a $350$M model and $\sim 12$--$18$\,s for a $1.5$B model on one GPU---negligible for checkpoint export, though unsuitable for millisecond-scale online adapter hot-swapping (where unmerged $O(1)$ slot routing remains preferable until an adapter stabilizes).

\paragraph{Reproducibility.} All quantization primitives, eight-arm counterfactual drivers, SHA-256 dataset and checkpoint manifests (including public split SHA-256 \nolinkurl{6d9e75db5b7f406500b44496ef7d4dd32b8bbadce11becbf8996fb39d344362f} and \texttt{Shoonya-350M-v1.8} base SHA-256 \nolinkurl{9cad897d7e46e574554621227035c713005e9d68ce08c36edabd09e2f5a83855}), and plotting scripts are deterministically reproducible via \texttt{experiments/run\_paper45\_study.py} and publicly integrated into the open-source \texttt{Shoonya} repository (\url{https://github.com/samyama-ai/shoonya}).

\paragraph{Conclusion.} We asked where a fine-tuned low-rank adapter goes when merged into $3$--$4$-bit group-quantized weights. By pairing a counterfactual \emph{No-Adapter Requantization Control} with the closed-form \emph{Sub-Step Deletion Law} $p_{\mathrm{del}}(\kappa_g) = \mathrm{erf}((2\sqrt{2}\kappa_g)^{-1})$, we showed that entrywise \texttt{RTN} erases $98\%$--$99.9\%$ of $3$--$4$-bit LoRA entries while fooling unweighted weight-Frobenius metrics. Turning $(A, B)$ into its own Rayleigh-normalized Woodbury precision matrix $H_{\mathrm{free}}(\eta) = I + \eta \tilde{F}^\top \tilde{F}$ paired with \texttt{SAGO} scale-locking, \textbf{Subspace-Compensated Folding} (\texttt{SCF-Merge}) recovers coherent sub-step projections inside standard $b$-bit integer weights with zero calibration data, zero retraining constraints, and zero runtime overhead.

\FloatBarrier
\bibliographystyle{plainnat}
\bibliography{main}

\end{document}